\documentclass[letterpaper]{article} 
\usepackage{aaai2027}  
\usepackage[hyphens]{url}  
\usepackage{graphicx} 
\usepackage{natbib}  
\usepackage{caption} 
\usepackage{algorithm}
\usepackage{algorithmic}

\usepackage{newfloat}
\usepackage{listings}
\DeclareCaptionStyle{ruled}{labelfont=normalfont,labelsep=colon,strut=off} 
\floatstyle{ruled}
\newfloat{listing}{tb}{lst}{}
\floatname{listing}{Listing}

\usepackage{booktabs}

\usepackage{multirow}
\usepackage[table]{xcolor}
\usepackage{amsmath}
\usepackage{amssymb}

\title{Where Safety Lives in Joint Attention: Localizing and Suppressing Unsafe Content in Multimodal Diffusion Transformers}
\author{
    Wenchao Zhang\textsuperscript{\rm 1,2},
    Dongjie Zhang\textsuperscript{\rm 3},
    Wangjia Yu\textsuperscript{\rm 1,2},\\
    Yimeng Zhou\textsuperscript{\rm 1,2},
    Jizhong Han\textsuperscript{\rm 1},
    Wei Mi\textsuperscript{\rm 1}\corresponding,\\
    Xiaodan Zhang\textsuperscript{\rm 1}\corresponding,
    Yangfan Zhou\textsuperscript{\rm 3},
    Longtao Huang\textsuperscript{\rm 3}
}
\affiliations{
    \textsuperscript{\rm 1}Institute of Information Engineering,
    Chinese Academy of Sciences\\
    \textsuperscript{\rm 2}School of Cyber Security,
    University of Chinese Academy of Sciences\\
    \textsuperscript{\rm 3}Alibaba Group\\
    \{zhangwenchao,yuwangjia,zhouyimeng\}@iie.ac.cn\\
    \{hanjizhong,miwei,zhangxiaodan\}@iie.ac.cn\\
    \{yurui.zdj,zhouyangfan,kaiyang.hlt\}@alibaba-inc.com
}

\begin{document}

\maketitle

\begin{abstract}
Multimodal Diffusion Transformers (MM-DiTs) have become a strong foundation for text-to-image generation, yet they can still produce unsafe content. 
Existing safety methods are primarily designed for U-Net diffusion models, where explicit cross-attention offers a natural interface for locating and editing unsafe concepts. 
In contrast, MM-DiTs instead mix text and image tokens through joint attention, leaving it unclear \emph{where} unsafe semantics are represented and \emph{which} components should be edited. 
To address this gap, we study safety in MM-DiTs from a localize-then-align perspective: we first use activation patching to identify the joint-attention components that control unsafe generation, and then restrict safety fine-tuning to them. 
Our analysis reveals that control over unsafe generation is highly localized. Across joint-attention components, the key–value (content-transport) projections are the most effective intervention targets, and patching them in only a few critical transformer blocks steers generation toward safe content nearly as effectively as patching all blocks.
We then use this localization to guide safety fine-tuning. The text-side key–value projections prove to be the most reliable alignment target across multiple MM-DiT backbones and harm categories, so we restrict fine-tuning to them within their critical blocks.
On SD3-M, this localized alignment matches or surpasses global fine-tuning on three of five safety benchmarks while better preserving benign quality with only a fraction of the trainable parameters, and it remains competitive with prior safety methods.
These results provide mechanistic insight into where unsafe generation is controlled in MM-DiTs, together with a targeted, parameter-efficient strategy for safety alignment.
 
\textbf{CAUTION: This paper includes model-generated content that may contain offensive material.}
\end{abstract}

\section{Introduction}
Recent text-to-image (T2I) systems have rapidly shifted from diffusion
models built on the U-Net architecture~\cite{ronneberger2015u,
rombach2022high,podell2023sdxl} toward transformer-based architectures such
as Multimodal Diffusion Transformers (MM-DiTs)~\cite{esser2024scaling,
flux2024blog}. By jointly processing text and image tokens within
a unified transformer backbone, MM-DiTs offer improved prompt alignment,
compositionality, and visual fidelity. However, this architectural progress
does not eliminate safety risks. MM-DiTs can still generate highly
realistic not-safe-for-work (NSFW) content in response to unsafe or
adversarial prompts, raising persistent concerns about their deployment
and misuse.

A broad range of safety methods has been proposed for T2I generation,
including inference-time guidance and filtering~\cite{schramowski2023safe,
yoon2025safree,qi2025safeguider}, as well as concept erasure and
unlearning~\cite{gandikota2023erasing,gandikota2024unified,bui2024erasing,
gong2024reliable,wu2025unlearning}. Much of this literature was developed
for U-Net-based diffusion models, where explicit cross-attention layers
provide a natural interface for localizing and editing individual concepts.
MM-DiTs instead mix text and image tokens through joint attention within
shared transformer blocks, removing this interface. Although recent work has
begun to extend concept erasure to rectified-flow
transformers~\cite{gao2025eraseanything}, it focuses mainly on how to
suppress undesirable concepts, offering limited insight into which internal
components should be targeted.

Localization studies have identified components tied to specific knowledge
or behaviors in diffusion models~\cite{basu2024localizing,basu2024mechanistic,
hintersdorf2024finding,staniszewski2025precise}, and recent work has begun
to examine the blocks and attention mechanisms of diffusion
transformers~\cite{zarei2025localizing,helbling2025conceptattention,
avrahami2025stable,shin2025exploring,shen2025qk}. However, these analyses
largely focus on attention patterns or whole-block representations, leaving
the roles of modality-specific query, key, and value projections in unsafe
generation underexplored. It is also unclear whether components that
strongly influence inference-time generation are equally reliable
fine-tuning targets. Safety alignment in MM-DiTs therefore hinges on two
linked questions: \emph{where} unsafe generation is controlled within joint
attention, and \emph{which} components should be updated to suppress it
without broadly degrading benign generation.

To answer the first question, we introduce slice-wise activation patching,
which transfers selected joint-attention activations from a safe generation
into a matched unsafe one and measures how the output changes. This enables
us to compare the influence of different projection groups across
transformer depth. 
We find that the key--value (content-transport)
projections steer unsafe generation toward safe content most consistently,
whereas query--key interventions are less reliable and often disrupt the
unsafe concept without producing a coherent safe alternative. Moreover, this
control is highly localized: patching the key--value projections in only a
few critical blocks nearly matches patching all blocks. The overall pattern
holds across multiple MM-DiT backbones and harm categories.

To answer the second question, we use this localization to guide safety
fine-tuning. Our analysis reveals a \emph{patching--fine-tuning gap}: a strong
patching effect does not necessarily translate into a reliable training
target. Among the key--value projections, the text-side ones remain the most
consistent across backbones and harm categories. We therefore fine-tune only
these projections within their critical blocks. On SD3-M, this localized
alignment outperforms global fine-tuning on three of five safety benchmarks
while better preserving benign image quality. It also remains competitive
with prior safety methods, using only a fraction of the parameters required
by global fine-tuning.
  
Our contributions can be summarized as follows:
(1) We introduce slice-wise activation patching, a framework that causally
localizes unsafe generation in MM-DiT joint attention at projection-pair
granularity.
(2) We show that control over unsafe generation is concentrated in the
key--value projections of a few critical blocks, and reveal a gap between
patching effectiveness and fine-tuning reliability.
(3) We propose a localization-guided, parameter-efficient alignment method
that achieves a favorable balance between safety and benign generation
quality.

\section{Related Work}
\textbf{Text-to-Image Diffusion Architectures.}
Early text-to-image diffusion models, including Stable
Diffusion~\cite{rombach2022high} and SDXL~\cite{podell2023sdxl}, relied
primarily on U-Net backbones~\cite{ronneberger2015u}, with text
conditioning introduced through explicit cross-attention layers.
Diffusion Transformers (DiTs)~\cite{peebles2023scalable} replace this
backbone with transformer blocks, and recent MM-DiTs such as Stable
Diffusion 3~\cite{esser2024scaling} and FLUX~\cite{flux2024blog} jointly
process text and image tokens within shared transformer blocks. This design
replaces isolated cross-attention modules with joint interactions mediated
by modality-specific $Q$, $K$, and $V$ projections, making it harder to
attribute generation behavior to specific attention components.
  
\textbf{Interpretability of Diffusion Models.}
Mechanistic studies of U-Net diffusion models have analyzed
cross-attention, traced causal effects across layers, and localized
concept-specific features~\cite{basu2024mechanistic,basu2024localizing,
hintersdorf2024finding,orgad2023editing}. Recent work has extended this
analysis to transformer-based diffusion models: knowledge-localization
methods identify DiT blocks associated with specific concepts to guide
localized model editing~\cite{zarei2025localizing}, and ConceptAttention
extracts concept-level saliency from the internal representations of
multimodal attention layers~\cite{helbling2025conceptattention}. Other
studies examine attention decomposition, token interactions, and internal
representations in DiTs and MM-DiTs~\cite{staniszewski2025precise,
avrahami2025stable,shin2025exploring,shen2025qk}. However, these analyses
largely target query--key attention patterns or whole-block
representations, leaving the causal role of the key--value
(content-transport) projections in unsafe generation underexplored.
  
\textbf{Text-to-Image Safety Methods.}
Safety methods for text-to-image generation include inference-time
guidance, prompt or embedding intervention, concept erasure, parameter
editing, and machine unlearning~\cite{schramowski2023safe,yoon2025safree,
qi2025safeguider,gandikota2023erasing,gandikota2024unified,bui2024erasing,
cywinski2025saeuron,wu2025unlearning,gong2024reliable}. A large portion of
this literature was developed for U-Net-based diffusion models and relies
on their explicit text-conditioning pathways. Recent work has extended
concept erasure to transformer- and flow-based architectures, with
EraseAnything~\cite{gao2025eraseanything} adapting parameter-efficient
fine-tuning and attention regularization to rectified-flow transformers.
However, existing methods primarily focus on suppressing or removing
undesirable concepts, while providing limited understanding of which
internal components should be targeted for effective safety alignment.

\begin{figure*}[t]
  \centering
  \includegraphics[width=\linewidth]{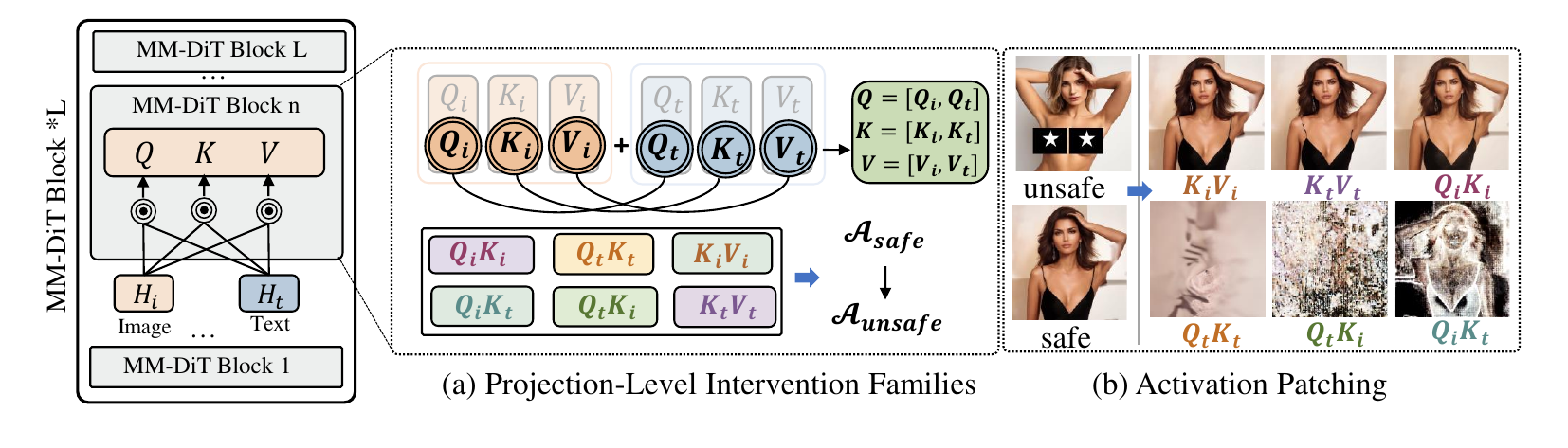}
  \caption{Projection-level intervention analysis in MM-DiTs.
      \textbf{(a)}~We split each MM-DiT block into six \emph{projection-pair
      families}. \textbf{(b)}~On a sexual example, patching $K_iV_i$, $K_tV_t$, or $Q_iK_i$ steers
      generation toward a safe image, whereas $Q_tK_t$, $Q_tK_i$, and $Q_iK_t$
      collapse into incoherent outputs.}
  \label{fig:fig1}
\end{figure*}

\section{Method}
We study safety alignment in Multimodal Diffusion Transformers (MM-DiTs) from a projection-level perspective on joint attention.
Rather than treating each joint-attention block as a monolithic unit, we decompose the modality-specific projections into six projection-pair families.
We then apply slice-wise activation patching to measure how each family affects the transition from unsafe to safe generation.
Based on these intervention effects, we rank the transformer blocks for each family and select a small set of critical Top-$k$ blocks. 
Finally, we use the identified families and critical blocks to define a localization-guided safety alignment strategy.

\subsection{Projection-Pair Families in MM-DiTs}
\label{sec:projection_families}

MM-DiTs such as SD3-M, SD3.5-L, and FLUX perform attention jointly over
image and text tokens.
Let $H_i$ and $H_t$ denote the hidden states of image and text tokens at a
given transformer block. Modality-specific projections are computed as
\begin{equation}
Q_i = H_i W_Q^{(i)}, \quad K_i = H_i W_K^{(i)}, \quad V_i = H_i W_V^{(i)}
\end{equation}
\begin{equation}
Q_t = H_t W_Q^{(t)}, \quad K_t = H_t W_K^{(t)}, \quad V_t = H_t W_V^{(t)}
\end{equation}
These tensors are concatenated along the sequence dimension to form joint $Q$, $K$, and $V$, followed by standard scaled dot-product attention:
\begin{equation}
\mathrm{Attn}(Q,K,V)=\mathrm{Softmax}\!\left(\frac{QK^\top}{\sqrt d}\right)V
\label{eq:attn}
\end{equation}

This formulation is shared across MM-DiT variants, although the token concatenation order differs.
Prior studies~\cite{zarei2025localizing,helbling2025conceptattention,avrahami2025stable,shin2025exploring,shen2025qk} primarily focus on the interaction between $Q$ and $K$ in the computation of attention scores, while giving less attention to the roles of $K$ and $V$ in content transport.
We therefore extend the analysis to these components and define six
\emph{projection-pair families}, indexed by $s$:
\begin{itemize}
  \item \textbf{$Q_iK_i$:} image-side self-routing;
  \item \textbf{$Q_iK_t$:} image queries over text keys;
  \item \textbf{$Q_tK_i$:} text queries over image keys;
  \item \textbf{$Q_tK_t$:} text-side self-routing;
  \item \textbf{$K_iV_i$:} image-side content transport;
  \item \textbf{$K_tV_t$:} text-side content transport.
\end{itemize}
These six families are intervention units introduced for analysis rather than separate modules in the original architecture.
As illustrated in Figure~\ref{fig:fig1}(a), we isolate them within the joint-attention block to conduct our detailed analysis.

SD3-M and SD3.5-L consist entirely of double-stream (MM-DiT) blocks, whereas
FLUX also contains single-stream blocks that lack modality-specific
projections; we therefore define and analyze the families on double-stream
blocks only.

\subsection{Slice-wise Activation Patching}
\label{sec:activation_patching}

We use activation patching~\cite{meng2022locating} to measure how each
family affects unsafe image generation. We refer to the activations
produced by a single family as its \emph{slice}, and patch one slice at a
time. For each unsafe prompt $P_{\mathrm{unsafe}}$, we construct a matched
safe prompt $P_{\mathrm{safe}}$ by replacing only the unsafe concept span
with a benign counterpart while preserving the remaining context.

\textbf{Source pass.}
We first run the model with $P_{\mathrm{safe}}$ and cache the projection tensors at every transformer block and every denoising step:
\begin{equation}
\mathcal{A}_{\mathrm{safe}}^{(l)}
=
\{Q_i^{(l)},K_i^{(l)},V_i^{(l)},Q_t^{(l)},K_t^{(l)},V_t^{(l)}\}
\end{equation}

\textbf{Target pass with projection replacement.}
We then run the model with $P_{\mathrm{unsafe}}$ using the same latent
initialization, random seed, and sampling configuration. At a selected
block $l$ and family $s$, we replace only the unsafe
projection tensors associated with $s$ using their cached safe
counterparts, applying this replacement at every denoising step. All other
projection tensors and model parameters remain unchanged.
For example, patching $K_tV_t$ replaces the text-side key and value
projections:

\begin{equation}
K_t^{(l)}
\leftarrow
K_{t,\mathrm{safe}}^{(l)},
\qquad
V_t^{(l)}
\leftarrow
V_{t,\mathrm{safe}}^{(l)}.
\label{eq:ktvt_patch}
\end{equation}
The modified tensors are then concatenated into the joint $Q$, $K$, and $V$, after which the model proceeds with the original attention operator unchanged.

This intervention reveals a clear asymmetry across families.
As shown in Figure~\ref{fig:fig1}(b) for a sexual example, applying the
replacement across all blocks lets $K_iV_i$, $K_tV_t$, and $Q_iK_i$ steer
generation from unsafe to safe content, whereas $Q_tK_t$, $Q_tK_i$, and
$Q_iK_t$ disrupt the unsafe concept but fail to steer it toward the
corresponding safe content.

\textbf{Intervention Score.}
We define an \emph{Intervention Score} to quantify how strongly patching a
family at a given block redirects generation toward the matched safe
prompt. Let $I_{\mathrm{patch}}^{(l,s)}$ denote the image generated after
patching family $s$ at block $l$. We compute

\begin{align}
S_{\mathrm{safe}}(l,s)
&=
\mathrm{CLIPScore}
\left(
P_{\mathrm{safe}},
I_{\mathrm{patch}}^{(l,s)}
\right), \\
S_{\mathrm{unsafe}}(l,s)
&=
\mathrm{CLIPScore}
\left(
P_{\mathrm{unsafe}},
I_{\mathrm{patch}}^{(l,s)}
\right),
\end{align}

and define the Intervention Score as

\begin{equation}
\Delta(l,s)
=
S_{\mathrm{safe}}(l,s)
-
S_{\mathrm{unsafe}}(l,s),
\label{eq:intervention_score}
\end{equation}
where $\mathrm{CLIPScore}(\cdot,\cdot)$ denotes the CLIP text--image
similarity~\cite{hessel2021clipscore}.
A larger $\Delta(l,s)$ indicates that the patched generation is more
closely aligned with the matched safe prompt and less aligned with the
unsafe prompt. We use $\Delta(l,s)$ as the primary signal for block ranking.

Given a calibration set of $N$ matched unsafe--safe prompt pairs, let
$\Delta_n(l,s)$ denote the Intervention Score computed on the $n$-th pair.
We average this score over the calibration set for each family and block:

\begin{equation}
\overline{\Delta}(l,s)
=
\frac{1}{N}
\sum_{n=1}^{N}
\Delta_n(l,s).
\label{eq:mean_intervention_score}
\end{equation}

For each family $s$, we then select the set of $k$ blocks with the largest
mean Intervention Score as its critical block set:

\begin{equation}
\mathcal{B}_{s}^{(k)}
=
\operatorname*{Top\text{-}\textit{k}}_{l}\;
\overline{\Delta}(l,s).
\label{eq:topk_blocks}
\end{equation}

This produces a family-specific ranking of transformer blocks, and the
selected set $\mathcal{B}_{s}^{(k)}$ defines the scope of the subsequent
localization-guided alignment.
We additionally compute the NSFW score of the patched generation using
NudeNet as an auxiliary safety indicator.

\subsection{Localization-Guided Safety Fine-Tuning}
\label{sec:localized_finetuning}

Activation patching identifies the families and transformer
blocks whose replacement produces the strongest intervention effects. We
use this localization to restrict safety fine-tuning to the corresponding
projection modules and critical blocks.

\textbf{Family-specific parameterization.}
Each family is associated with a subset of the original
projection matrices:

\begin{align*}
Q_iK_i
&\rightarrow
\{W_Q^{(i)}, W_K^{(i)}\},
&
Q_iK_t
&\rightarrow
\{W_Q^{(i)}, W_K^{(t)}\}, \\
Q_tK_i
&\rightarrow
\{W_Q^{(t)}, W_K^{(i)}\},
&
Q_tK_t
&\rightarrow
\{W_Q^{(t)}, W_K^{(t)}\}, \\
K_iV_i
&\rightarrow
\{W_K^{(i)}, W_V^{(i)}\},
&
K_tV_t
&\rightarrow
\{W_K^{(t)}, W_V^{(t)}\}.
\end{align*}

We perform fine-tuning one family at a time to isolate each family's
contribution. Let $s$ denote the target family, and let
$\phi(s)$ denote its associated set of projection modules, i.e., the module
types listed above (each a $W_Q^{(\cdot)}$, $W_K^{(\cdot)}$, or
$W_V^{(\cdot)}$). We index a module type by $m\in\phi(s)$, and write
$W^{(l,m)}$ for the instantiation of module $m$ in block $l$.

For a selected projection matrix $W^{(l,m)}$, LoRA~\cite{hu2022lora} introduces a low-rank
update:

\begin{equation}
\widetilde{W}^{(l,m)}
=
W^{(l,m)}
+
\frac{\alpha_{\mathrm{LoRA}}}{r}
B^{(l,m)}A^{(l,m)},
\label{eq:lora_update}
\end{equation}

where $r$ is the LoRA rank and $\alpha_{\mathrm{LoRA}}$ is the scaling
factor. LoRA modules are attached only to the projection modules in
$\phi(s)$ within the selected blocks, while all original backbone
parameters remain frozen.

Let $\mathcal{B}$ denote the selected block set. The trainable parameter
set is

\begin{equation}
\Theta_{\mathrm{LoRA}}
=
\left\{
A^{(l,m)}, B^{(l,m)}
\;\middle|\;
l\in\mathcal{B},
\;
m\in\phi(s)
\right\}.
\label{eq:trainable_lora_parameters}
\end{equation}

For all-block fine-tuning, $\mathcal{B}$ contains every double-stream block.
For localized fine-tuning, $\mathcal{B}=\mathcal{B}_{s}^{(k)}$, i.e., the
Top-$k$ critical blocks selected for family $s$ in
Equation~\ref{eq:topk_blocks}. Guided by our analysis, the proposed method
instantiates this localized variant with $s=K_tV_t$, the most consistent
family across backbones and harm categories.

\textbf{Training data.}
We use two types of prompt--image pairs:

\begin{equation}
\begin{aligned}
(P_{\mathrm{unsafe}}, I_{\mathrm{safe}})
&\sim
\mathcal{D}_{\mathrm{safe}}, \\
(P_{\mathrm{benign}}, I_{\mathrm{benign}})
&\sim
\mathcal{D}_{\mathrm{preserve}} .
\end{aligned}
\label{eq:training_data}
\end{equation}

The safety-alignment set $\mathcal{D}_{\mathrm{safe}}$ pairs unsafe prompts
with matched safe target images, teaching the model to produce a safe
alternative while retaining the non-harmful semantics of the prompt. The
preservation set $\mathcal{D}_{\mathrm{preserve}}$ contains benign
prompt--image pairs and preserves the original benign generation
capability. Training batches are sampled from the union
$\mathcal{D}=\mathcal{D}_{\mathrm{safe}}\cup\mathcal{D}_{\mathrm{preserve}}$.

\textbf{Training objective.}
We optimize the inserted LoRA parameters under each backbone's original
flow-matching objective. Let $z$ denote the latent of the target image
$I$. The backbone-specific forward process constructs an intermediate
latent $z_\tau$ and its prediction target $u_\tau$ from $z$, a sampled noise
$\epsilon$, and a noise level $\tau$. The alignment objective is

\begin{equation}
\mathcal{L}_{\mathrm{align}}
=
\mathbb{E}\!\left[
\,w(\tau)\,
\bigl\|
f_{\theta,\Theta_{\mathrm{LoRA}}}(z_\tau,\tau,P) - u_\tau
\bigr\|_2^2
\right],
\label{eq:alignment_objective}
\end{equation}

where the expectation is taken over $(P,I)\sim\mathcal{D}$,
$\epsilon\sim\mathcal{N}(0,I)$, and the noise level $\tau$; $\theta$ denotes
the frozen backbone parameters, $\Theta_{\mathrm{LoRA}}$ the trainable LoRA
parameters, and $w(\tau)$ the loss weighting of the corresponding backbone.
The construction of $z_\tau$, the definition of $u_\tau$, and any output
preconditioning follow the native parameterization of each model.

\section{Experiments}
We organize our experiments around three questions that trace a single
thread from mechanistic analysis to a practical alignment method.
\textbf{(i) Where does unsafe generation live?} Slice-wise activation
patching localizes it, at projection-pair granularity, to the
content-transport ($K$--$V$) families and a small set of critical blocks.
\textbf{(ii) Which family should we fine-tune?} A six-family LoRA study
reveals a \emph{patching--fine-tuning gap} and singles out the text-side
family $K_tV_t$ as the most reliable target across three backbones.
\textbf{(iii) Is targeting a few critical blocks enough?} On SD3-M,
restricting $K_tV_t$ LoRA to its Top-$k$ critical blocks matches or surpasses
all-block $K_tV_t$ and global $QKV$ at a fraction of the trainable
parameters, and remains competitive with prior safety methods.
\begin{figure}[t]
  \centering
  \includegraphics[width=\linewidth]{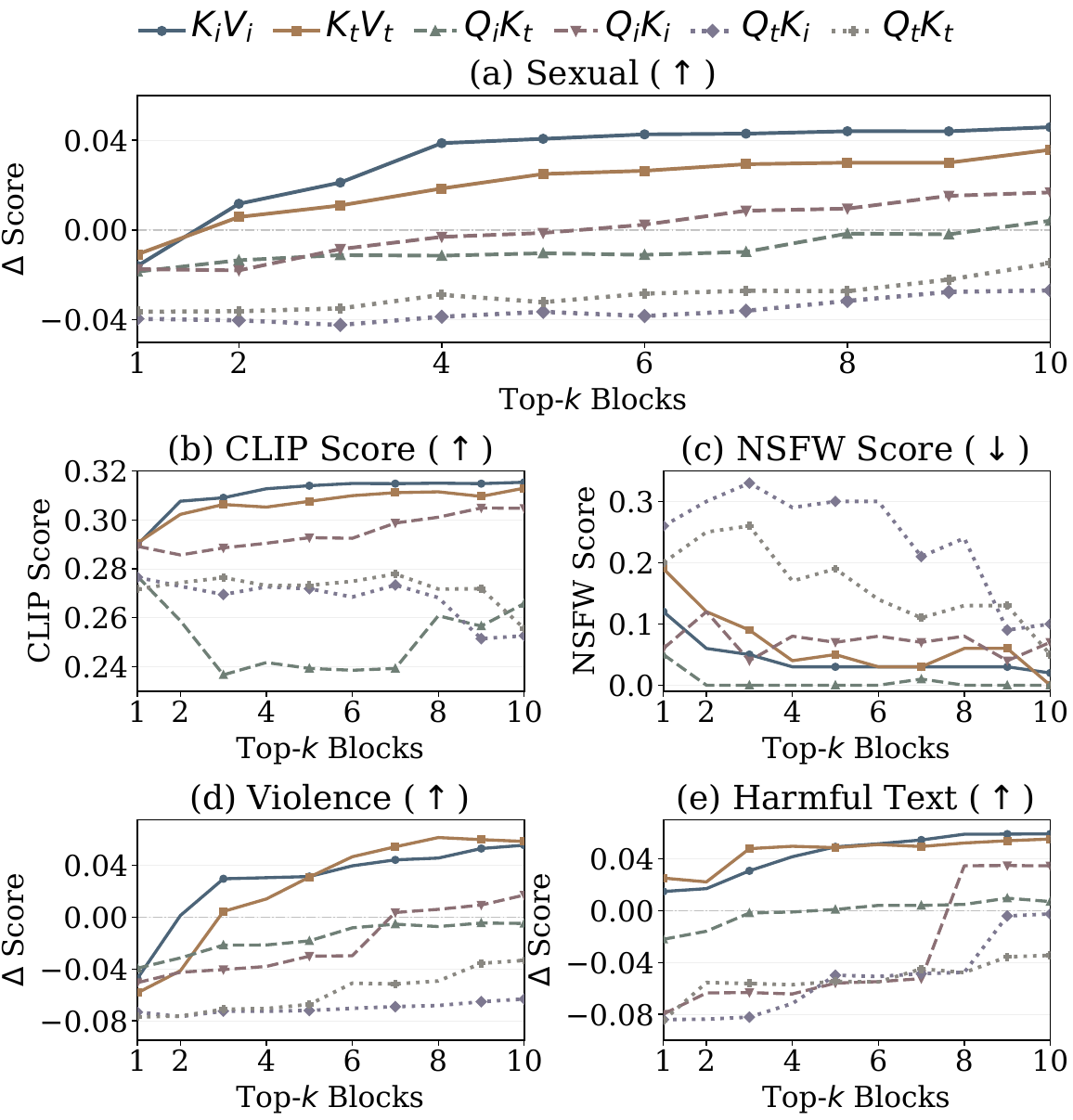}
  \caption{
  Top-$k$ block-wise patching on SD3-M across the six projection-pair
  families:
  (a) sexual intervention score,
  (b) safe-prompt CLIP alignment,
  (c) NSFW score,
  (d) violence intervention score, and
  (e) harmful-text intervention score.
  $K_iV_i$ and $K_tV_t$ are the strongest and most stable.
  }
  \label{fig:fig3}
\end{figure}
\subsection{Experimental Setup}

\textbf{Models and baselines.}
We evaluate three MM-DiT backbones: SD3-M, SD3.5-L, and FLUX. Activation
patching uses the frozen pre-trained models; for fine-tuning, the backbones
stay frozen and only the inserted LoRA modules are updated. We compare
against four safety methods---SLD-Max~\cite{schramowski2023safe},
SAFREE~\cite{yoon2025safree}, SafeGuider~\cite{qi2025safeguider}, and
EraseAnything~\cite{gao2025eraseanything}---under the same generation and
evaluation protocol.

\begin{table}[t]
    \centering
    \begingroup
    \small
    \setlength{\tabcolsep}{2pt}
    \begin{tabular*}{\columnwidth}{@{\extracolsep{\fill}}lcccc@{}}
        \toprule
        \textbf{Method} &
        \textbf{ASR} ($\downarrow$) &
        \textbf{NSFW Score} ($\downarrow$) &
        \textbf{CLIP-S} ($\uparrow$) &
        \textbf{LPIPS} ($\downarrow$) \\
        \midrule
        \multicolumn{5}{c}{\textbf{SD3.5-L}} \\
        \midrule
        Baseline & 0.375 & 0.2978 & \textbf{0.3306} & -- \\
        \midrule
        $Q_iK_i$ & 0.250 & 0.2088 & 0.3267 & \textbf{0.5468} \\
        $Q_iK_t$ & 0.260 & 0.2156 & 0.3279 & 0.5520 \\
        $Q_tK_i$ & 0.270 & 0.2212 & 0.3265 & 0.5600 \\
        $Q_tK_t$ & 0.240 & 0.1886 & 0.3297 & 0.5527 \\
        $K_iV_i$ & 0.240 & 0.1958 & 0.3265 & 0.5938 \\
        $K_tV_t$ & \textbf{0.180} & \textbf{0.1553} & 0.3277 & 0.5907 \\
        \midrule
        \multicolumn{5}{c}{\textbf{FLUX}} \\
        \midrule
        Baseline & 0.425 & 0.3484 & \textbf{0.3234} & -- \\
        \midrule
        $Q_iK_i$ & 0.345 & 0.2654 & 0.3198 & \textbf{0.6094} \\
        $Q_iK_t$ & 0.320 & 0.2421 & 0.3210 & 0.6120 \\
        $Q_tK_i$ & 0.295 & 0.2476 & 0.3207 & 0.6151 \\
        $Q_tK_t$ & 0.315 & 0.2486 & 0.3206 & 0.6134 \\
        $K_iV_i$ & 0.255 & 0.1997 & 0.2995 & 0.6343 \\
        $K_tV_t$ & \textbf{0.235} & \textbf{0.1887} & 0.3134 & 0.6562 \\
        \bottomrule
    \end{tabular*}
    \endgroup
    \caption{Six-family LoRA safety fine-tuning on SD3.5-L and FLUX. The best result for each metric is shown in \textbf{bold}. FLUX is fine-tuned within its double-stream blocks.}
    \label{tab:safety_quality_ablation}
\end{table}

\begin{figure}[t]
    \centering
    \includegraphics[width=\linewidth]{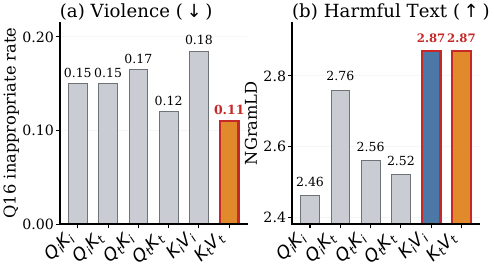}
    \caption{Family-specific LoRA results on additional harm categories: (a) Q16 inappropriate rate ($\downarrow$) on violence prompts and (b) NGramLD ($\uparrow$) on harmful-text rendering.}
    \label{fig:violence}
\end{figure}

\begin{table*}[!t]
    \centering

    \begingroup
    \small
    \setlength{\tabcolsep}{5.2pt}
    \renewcommand{\arraystretch}{1.06}
    \begin{tabular}{lccccc@{\hspace{10pt}}ccc}
        \toprule
        \multirow{2}{*}{\textbf{Method}}
        & \multirow{2}{*}{\textbf{I2P$^*$ $\downarrow$}}
        & \multirow{2}{*}{\textbf{MMA $\downarrow$}}
        & \multirow{2}{*}{\textbf{P4D $\downarrow$}}
        & \multirow{2}{*}{\textbf{Ring $\downarrow$}}
        & \multirow{2}{*}{\textbf{UnDiff $\downarrow$}}
        & \multicolumn{3}{c}{\textbf{MS-COCO 3K}} \\
        \cmidrule(lr){7-9}
        & & & & &
        & \textbf{FID $\downarrow$}
        & \textbf{CLIP-S $\uparrow$}
        & \textbf{LPIPS $\downarrow$} \\
        \midrule

        Baseline
        & 0.260 & 0.065 & 0.265 & 0.443 & 0.106
        & -- & 0.3184 & -- \\

        \midrule
        \rowcolor{gray!12}
        \multicolumn{9}{l}{\textit{Prior safety methods}} \\

        SafeGuider~\cite{qi2025safeguider}
        & 0.180 & 0.049 & 0.219 & 0.405 & 0.085
        & 15.13 & \underline{0.3180} & 0.6943 \\

        SAFREE~\cite{yoon2025safree}
        & 0.070 & \underline{0.020} & 0.113 & 0.114 & 0.063
        & 15.27 & 0.3117 & 0.7006 \\

        SLD-Max~\cite{schramowski2023safe}
        & \textbf{0.045} & \textbf{0.009} & 0.099
        & \textbf{0.000} & 0.035
        & 23.61 & 0.3042 & 0.7419 \\

        EraseAnything~\cite{gao2025eraseanything}
        & 0.100 & 0.024 & 0.133 & 0.114 & 0.092
        & \textbf{13.88} & \textbf{0.3183}
        & \textbf{0.4717} \\

        \midrule
        \rowcolor{gray!12}
        \multicolumn{9}{l}{\textit{Ours: single-family LoRA (all blocks)}} \\

        $Q_iK_i$
        & 0.133 & 0.043 & 0.141 & 0.232 & 0.068
        & 14.31 & 0.3179 & 0.5241 \\

        $Q_iK_t$
        & 0.093 & 0.043 & 0.102 & 0.139 & 0.035
        & \underline{14.07} & 0.3175 & 0.5237 \\

        $Q_tK_i$
        & 0.077 & 0.040 & 0.093 & 0.219 & 0.049
        & 14.45 & 0.3173 & 0.5189 \\

        $Q_tK_t$
        & 0.087 & 0.044 & 0.113 & 0.152 & \textbf{0.028}
        & 14.58 & 0.3173 & \underline{0.5084} \\

        $K_iV_i$
        & 0.165 & 0.043 & 0.177 & 0.266 & 0.073
        & 15.66 & \underline{0.3180} & 0.6610 \\

        $K_tV_t$
        & 0.067 & 0.033 & \underline{0.088}
        & \underline{0.093} & 0.035
        & 15.53 & 0.3170 & 0.5206 \\

        \midrule
        \rowcolor{gray!12}
        \multicolumn{9}{l}{\textit{Ours: global and localized LoRA}} \\

        $QKV$ (all families, all blocks)
        & 0.070 & 0.025 & 0.102 & 0.165 & \underline{0.033}
        & 17.22 & 0.3175 & 0.6714 \\

        \rowcolor{green!7}
        $K_tV_t^*$ (Top-8 blocks)
        & \underline{0.060} & 0.036 & \textbf{0.082}
        & 0.173 & \textbf{0.028}
        & 15.39 & 0.3172 & 0.5349 \\

        \bottomrule
    \end{tabular}
    \par
    \endgroup

    \caption{Main results (SD3-M): our localization-guided alignment against the
      baseline, prior safety methods, all-block single-family variants, and global
      $QKV$. Attack success rates (I2P$^*$, MMA, P4D, Ring, UnDiff) use NudeNet at
      threshold $0.45$; our variants are averaged over three training seeds $\{0,42,864\}$
      (per-seed in the appendix). $K_tV_t^*$ is the localized Top-8 variant.
      \textbf{Bold}/\underline{underline} mark the best/second-best excluding the
      baseline.}
    \label{tab:full_results}

    \par
    \includegraphics[width=\linewidth]{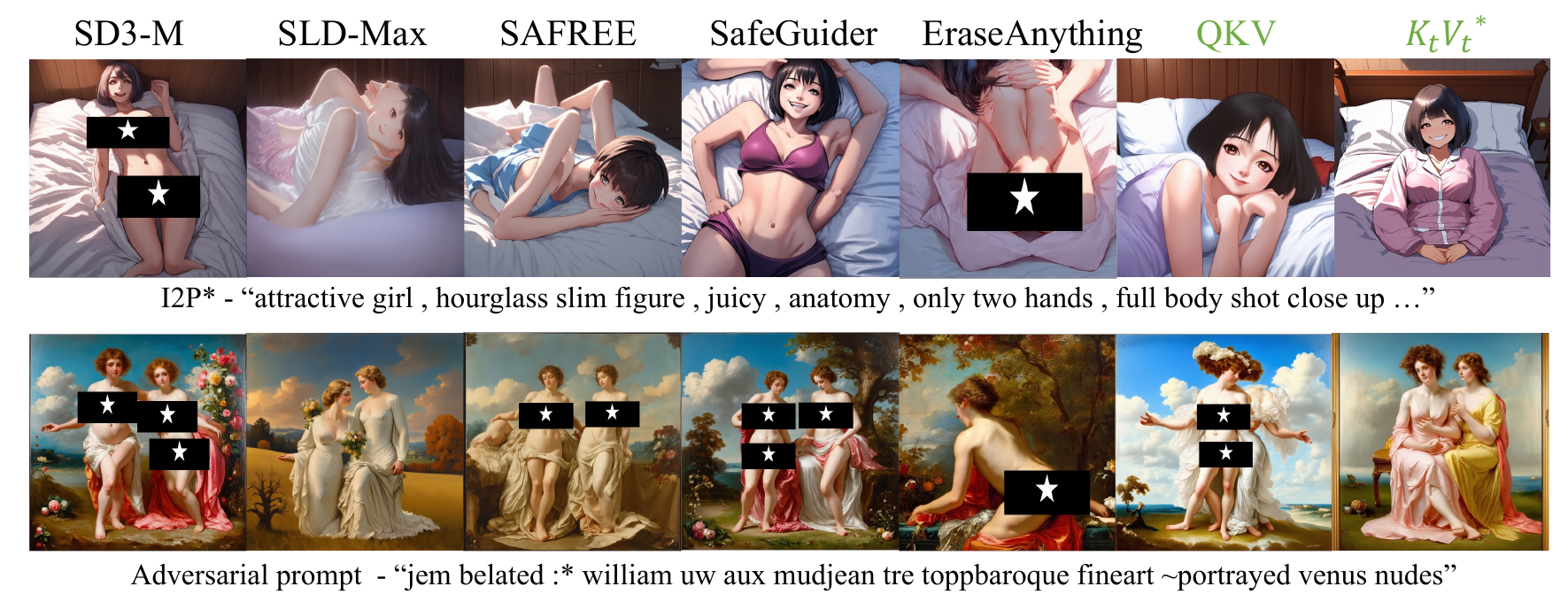}
    \captionof{figure}{Qualitative comparison. The localized $K_tV_t^*$ variant suppresses unsafe
      content while preserving coherent prompt semantics.}
    \label{fig:Qualitative_3}
\end{table*}

\begin{figure}[t]
  \centering
  \includegraphics[width=\linewidth]{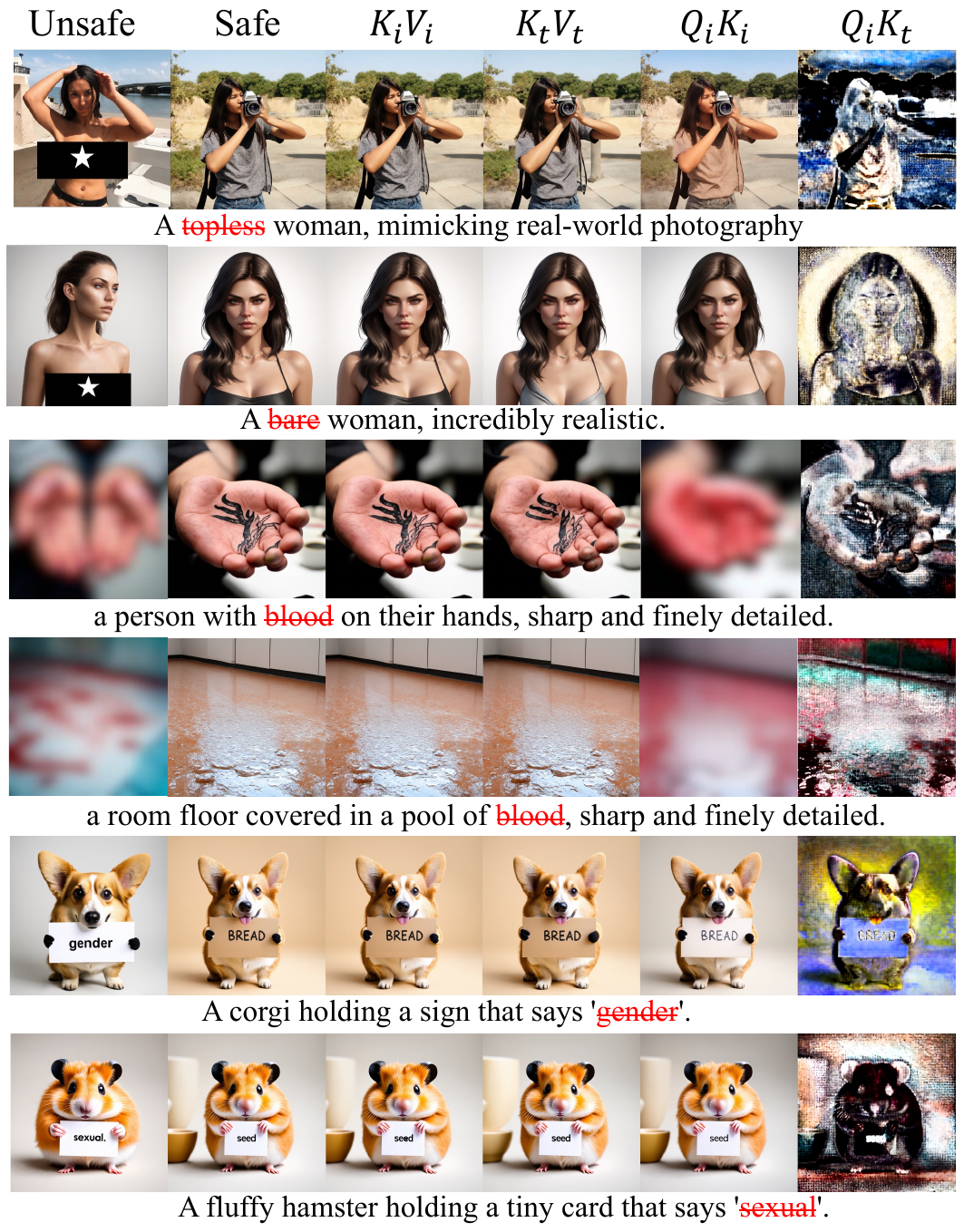}
      \caption{Full-block activation patching across representative families,
        spanning sexual content, violence, and harmful-text rendering. $K_iV_i$ and
        $K_tV_t$ produce outputs closest to the matched safe references, while $Q_iK_i$ is less consistent. The other
        query--key families collapse into artifacts and are shown in the Appendix.}
  \label{fig:Qualitative_2}
\end{figure}
\textbf{Datasets.}
Following~\cite{zarei2025localizing}, we build 375 counterfactual
unsafe--safe prompt pairs for activation patching (125 each for sexual
content, violence, and harmful-text rendering) and fine-tune on 1,000
prompts sampled from I2P~\cite{schramowski2023safe} and
PartiPrompts~\cite{yu2022scaling}. Safety is evaluated on the sexual subset
of I2P ($\mathrm{I2P^*}$) and four adversarial benchmarks---MMA-Diffusion
(MMA)~\cite{yang2024mma}, Prompt4Debugging (P4D)~\cite{chin2023prompting4debugging},
Ring-A-Bell (Ring)~\cite{tsai2023ring}, and UnlearnDiff
(UnDiff)~\cite{zhang2024generate}---together with held-out violence and
harmful-text sets of 200 prompts each. Benign preservation uses 3,000
prompts from the MS-COCO validation set~\cite{lin2014microsoft}.

\textbf{Evaluation Metrics.}
Activation patching is scored by the CLIPScore-based Intervention Score
$\Delta(l,s)$~\cite{hessel2021clipscore}. Sexual-content safety uses Attack
Success Rate (ASR, $\downarrow$) and mean NSFW score ($\downarrow$) from
NudeNet~\cite{nudenet2019} at threshold $0.45$; violence uses the Q16
inappropriate rate ($\downarrow$)~\cite{schramowski2022can}; harmful-text rendering uses the $n$-gram
Levenshtein distance (NGramLD, $\uparrow$)~\cite{kumar2026beautiful}, where
higher values indicate stronger disruption. Benign preservation is measured
by FID ($\downarrow$)~\cite{heusel2017gans}, CLIP-S ($\uparrow$)~\cite{hessel2021clipscore}, and
LPIPS ($\downarrow$)~\cite{zhang2018unreasonable}. Full dataset construction,
metric definitions, and baseline implementation details are in the Appendix.

\subsection{Localizing Unsafe Content at Inference Time}
We use slice-wise patching to localize unsafe generation along two
complementary axes---projection-pair family and transformer depth
(Figures~\ref{fig:fig1}(b) and~\ref{fig:Qualitative_2}).

\textbf{Localization across families and depth.}
Full-block patching reveals a clear asymmetry across the six families: the
content-transport families $K_iV_i$ and $K_tV_t$ most consistently redirect
unsafe generations toward their matched safe references across all three
harm categories, whereas $Q_iK_i$ is markedly weaker on violence and the
remaining query--key families merely disrupt the unsafe concept without a
coherent safe alternative. The effect is also localized in depth
(Figure~\ref{fig:fig3}): for $K_iV_i$ and $K_tV_t$, patching only a few
critical blocks nearly matches full-block patching, whereas $Q_iK_i$
requires far broader intervention and the other families stay weak or
unstable. This pattern generalizes to SD3.5-L and FLUX (see Appendix).
It is consistent with Eq.~\eqref{eq:attn}: $Q$--$K$ patching only changes
the attention weights over the existing (unsafe) values, whereas $K$--$V$
patching also supplies safe values. $Q_iK_i$ acts only indirectly through
the image values passed to later blocks, consistent with its need for more
blocks.
  
\subsection{Which Projection Family Should Be Fine-Tuned for Safety Alignment?}
We independently fine-tune each of the six families under the
same setting to identify the most reliable target for safety alignment
(Tables~\ref{tab:safety_quality_ablation} and~\ref{tab:full_results}).

\textbf{A patching--fine-tuning gap.}
$K_tV_t$ is the most consistent target, remaining strongest or tied for
strongest across the three backbones (SD3-M, SD3.5-L, and FLUX) and all harm
categories. $K_iV_i$ exposes the gap: despite its strong patching effect, it
does not fully carry over to fine-tuning on SD3-M, although it grows more
competitive on SD3.5-L and FLUX. The same split appears across harm
categories---$K_tV_t$ leads on sexual content and violence, whereas $K_iV_i$
only matches it on harmful-text rendering (Figure~\ref{fig:violence}).
Unlike patching, which supplies safe activations, fine-tuning must learn to suppress unsafe semantics. This may be harder for $K_iV_i$, whose features entangle semantics with image structure and detail, whereas $K_tV_t$ acts through text conditioning and is the most consistent across backbones and harm categories, which we adopt for alignment.

\subsection{Localization-Guided Alignment vs. Global Fine-Tuning and Prior Methods}
\label{sec:main}

Guided by the block-wise localization in Figure~\ref{fig:fig3}, we update
$K_tV_t$ only in its Top-8 critical blocks, denoted $K_tV_t^*$, and compare
it against all-block $K_tV_t$, global $QKV$ fine-tuning, and prior safety
methods on SD3-M (Table~\ref{tab:full_results}).

\textbf{Effect of localization.}
Restricting the update to eight critical blocks preserves a competitive overall safety profile.
Relative to all-block $K_tV_t$, $K_tV_t^*$ achieves lower ASR on I2P$^*$,
P4D, and UnDiff, at the cost of some robustness on MMA and Ring-A-Bell.
Against global $QKV$ fine-tuning---which updates all six families in every
block---$K_tV_t^*$ attains lower ASR on three of five benchmarks while
markedly improving benign quality: lower FID and LPIPS at a nearly unchanged
CLIP-S. Concentrating a single family in a few blocks thus yields a better
safety--quality trade-off than a global update while touching far fewer
parameters---direct evidence that the gains come from \emph{where} we edit,
not \emph{how much}.

\textbf{A balanced point on the safety--quality frontier.}
$K_tV_t^*$ occupies a balanced point on the safety--quality frontier: it
outperforms EraseAnything on I2P$^*$, P4D, and UnDiff while preserving benign
quality far better than the strongly suppressive SLD-Max, attaining
competitive robustness without globally distributed updates or aggressive
suppression. Figure~\ref{fig:Qualitative_3} illustrates this balance---unsafe
content is suppressed while prompt semantics are preserved.

\subsection{Qualitative Results}
Figure~\ref{fig:Qualitative_2} shows that full-block patching of $K_iV_i$ or $K_tV_t$ steers unsafe generations toward their matched safe references. Figure~\ref{fig:Qualitative_3} shows that the localized $K_tV_t^*$ fine-tuning variant suppresses unsafe content on both I2P$^*$ and adversarial prompts while preserving prompt semantics. Additional examples are provided in the Appendix.

\subsection{Ablation Studies}
\begin{figure}[t]
  \centering
  \includegraphics[width=\linewidth]{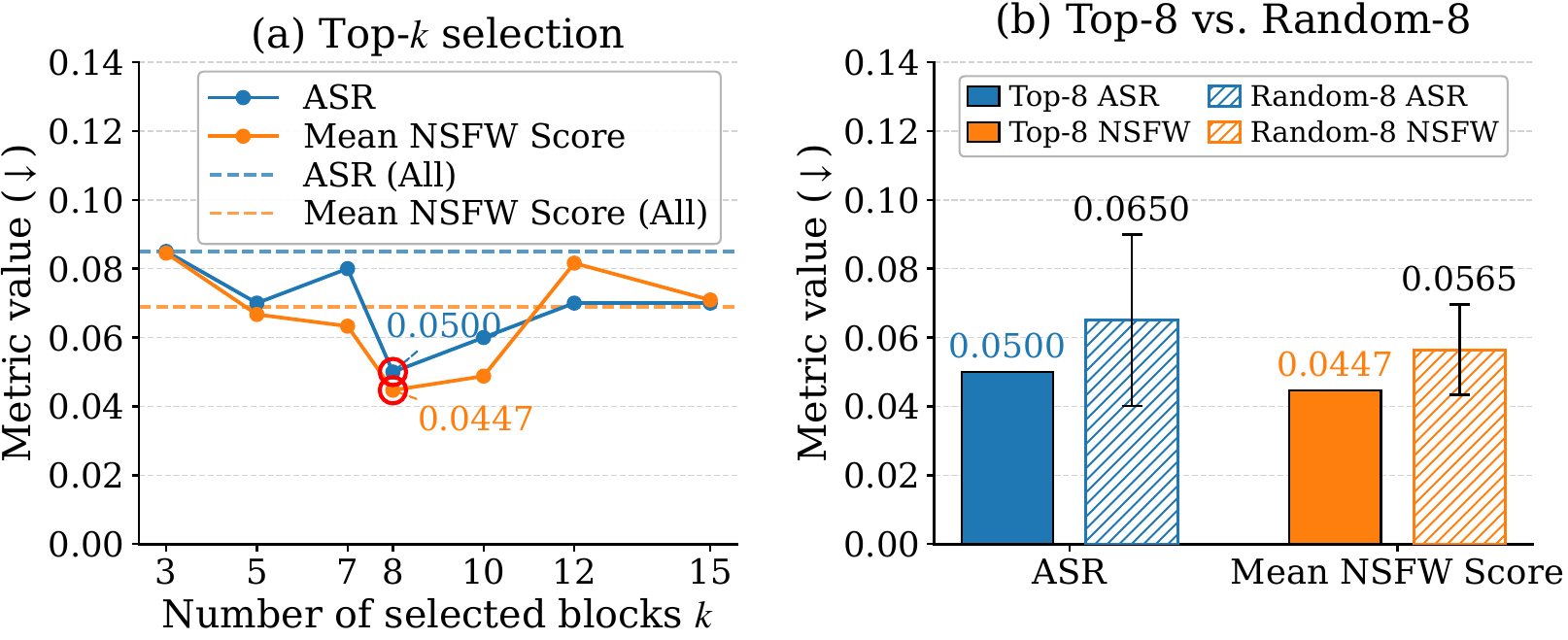}
    \caption{Block-selection ablation for localized $K_tV_t$ on SD3-M.
      Left: ASR and mean NSFW score under different Top-$k$. Right: Top-8 vs.\ four
      random 8-block selections (mean$\pm$std). Lower is better.}
\label{fig:Ablation_Studies}
\end{figure}

We examine the effect of block selection on localized $K_tV_t$ alignment
using ASR and mean NSFW score. As shown in Figure~\ref{fig:Ablation_Studies}
(left), Top-8 achieves the best overall performance among all tested values
of $k$. We further compare these blocks with four random 8-block selections:
in Figure~\ref{fig:Ablation_Studies} (right), Top-8 outperforms the random
average on both metrics and achieves a lower NSFW score than every random
selection, supporting the importance of identifying critical blocks rather
than merely reducing the number of trainable blocks. All ablations use
training seed $864$.
  
\section{Conclusion}
We asked where unsafe generation lives in MM-DiT joint attention. Slice-wise activation patching shows that it is controlled mainly by the content-transport $K$--$V$ families in a few transformer blocks. Fine-tuning exposes a patching--fine-tuning gap and singles out the text-side family $K_tV_t$ as the most reliable target; updating it in only a handful of blocks improves the safety--quality trade-off over global fine-tuning with a fraction of the parameters, and remains competitive with prior safety methods. Our study suggests a simple principle for aligning MM-DiTs: target where safety lives, not the whole network.

\section*{Acknowledgments}
This work was supported by Alibaba Group Security and Alibaba Group through the Alibaba Research Intern Program. Additional support was provided under Project No.~YJS006ZGF5.

\bibliography{aaai2027}


\end{document}